\pdfoutput=1
\ifdefined\pdfminorversion\pdfminorversion=7\fi
\PassOptionsToPackage{numbers,sort&compress,square}{natbib}
\documentclass[11pt,a4paper,onecolumn]{preprint}
\usepackage{custom}

\usepackage{xspace}
\usepackage{booktabs}
\usepackage{graphicx}
\usepackage{colortbl}
\usepackage{multirow}
\usepackage{makecell}
\usepackage{tabularx}
\usepackage{array}
\usepackage{subcaption}
\usepackage{etoolbox}
\usepackage{caption}

\definecolor{hi}{HTML}{3B6BF6}
\definecolor{lo}{HTML}{DC2626}

\newif\ifarxiv
\arxivtrue
\newcommand{\method}{\textsc{PROFIT}\xspace}
\newcommand{\up}{\ensuremath{\uparrow}}
\newcommand{\down}{\ensuremath{\downarrow}}
\newcommand{\vect}[1]{\mathbf{#1}}
\newcommand{\R}{\mathbb{R}}

\setheadertext{Compile, Don't Render: Direct Code-to-Video Generation Without 3D Proxy}
\title{Compile, Don't Render: Direct Code-to-Video Generation Without 3D Proxy}

\author[1,2]{Yanwei Huang}
\author[1,3]{Mingxuan Zhu}
\author[1,4]{Minghui Guo}
\author[1,2]{Xinyu Liu}
\author[1,5]{Shujie Li}
\author[1]{Shiyuan Liu}
\author[2]{Arpit Narechania}
\author[1]{Yuanxing Zhang}
\affil[1]{KlingAI Research} 
\affil[2]{HKUST} 
\affil[3]{Shanghai Jiaotong University}
\affil[4]{NUS}
\affil[5]{University of Hong Kong}

\begin{abstract}
Executable 3D scene programs (e.g., Blender, Three.js) provide an exact, editable way to control object trajectories, 3D occlusions, camera motion, and multi-shot cuts in video generation.
Existing code-to-video pipelines rely on a slow proxy-rendering step: a 3D engine renders a proxy video, which a video VAE encodes into reference tokens.
This adds heavy rendering overhead and creates a gap between synthetic proxies and real video.
We introduce \method{}, a new proxy-free code-to-video generation paradigm that removes external 3D rendering and reference VAE encoding at inference while keeping the video DiT frozen.
Instead of rendering pixels, \method{} compiles 3D scene code into per-frame geometry, scene attributes, and a 3D floor grid, and maps them with a 3D encoder directly into the backbone's reference latent space.
End-to-end fine-tuning on real videos further adapts the predicted latents to the frozen DiT, improving trajectory accuracy, scene structure, and visual aesthetics.
At inference, \method{} speeds up conditioning by 42--240$\times$ over textureless 3D proxies and end-to-end generation by 1.11--1.57$\times$ (up to 1.96--2.12$\times$ when paired with early-step injection).
Across two video backbones, \method{} consistently outperforms native generation across compositional, 3D physics, trajectory, and multi-shot video benchmarks, including up to 3.2$\times$ higher object bounding-box overlap on \textsc{Physion} and +0.174 DINO similarity to 3D proxies, while matching or surpassing rendered 3D proxies in motion alignment and visual quality.
\end{abstract}

\makeatletter
\renewcommand{\abscontent}{%
    \par\noindent
    \textbf{Abstract $\vert$}\enspace
    {\absfont\theabstract\par}
    \@ifundefined{@keywords}{}{%
        \vskip1em
        \noindent\keywordsfont Keywords: \@keywords
    }%
}

\patchcmd{\maketitle}
    {\vskip8pt}
    {%
        \vskip8pt
        \begin{center}
            \includegraphics[
                width=\textwidth,
                keepaspectratio
            ]{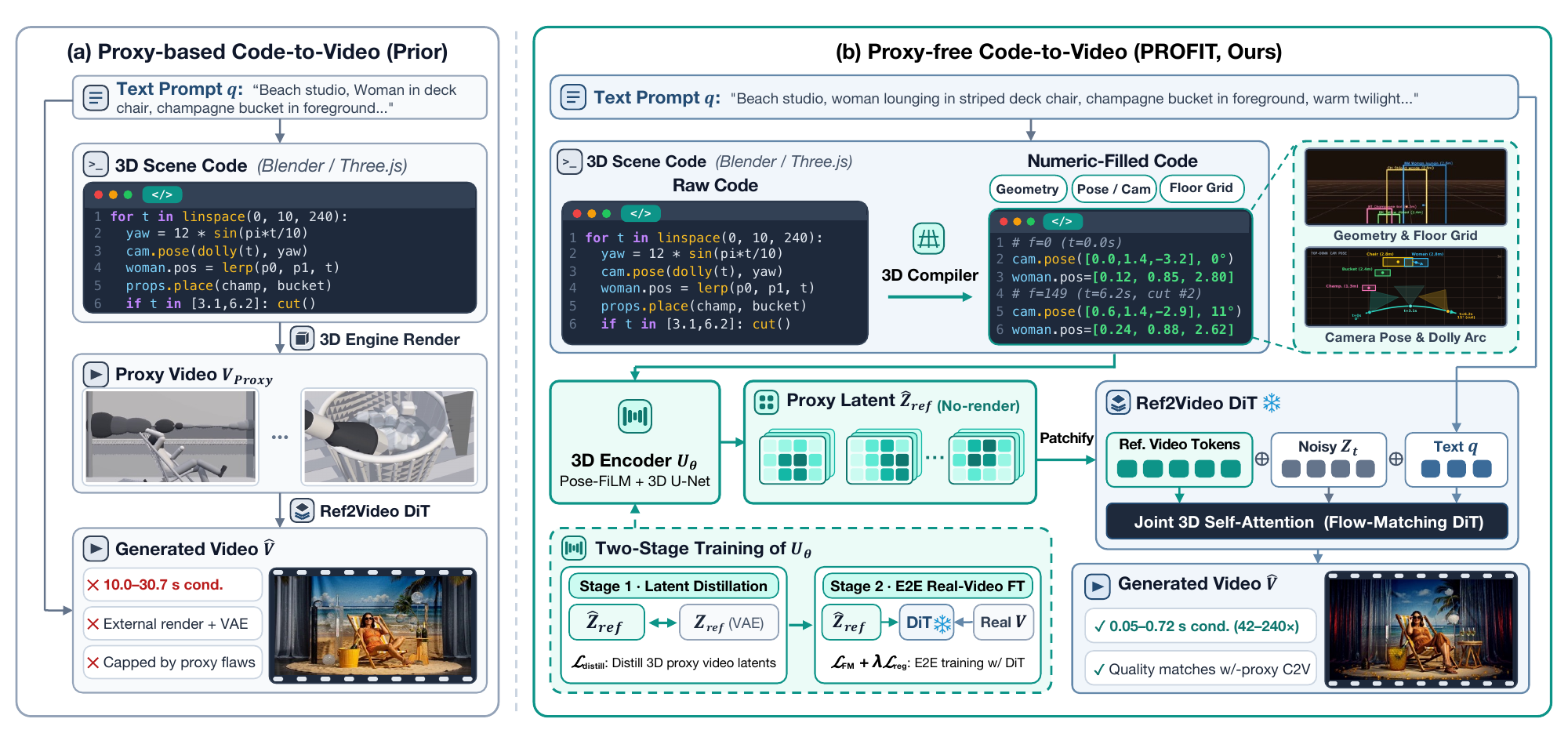}
            \captionsetup{
                font=small,
                skip=5pt,
                justification=justified,
                singlelinecheck=false
            }
            \captionof{figure}{%
                Comparison of (a) Proxy-based Code-to-Video vs.\ (b) Proxy-free Code-to-Video (\method{}).
                Starting from a text prompt $q$, an LLM or user authors executable 3D scene code.
                Conventional pipelines (left) invoke an external 3D rendering engine and video VAE to construct reference latents (10.0--30.7\,s conditioning time per clip on a single GPU).
                \method{} (right) compiles 3D scene code into per-frame geometry, camera pose, and 3D floor-grid features, mapping them through a 3D encoder $\mathcal{U}_\theta$ directly into the frozen Ref2V DiT's reference latent space in 0.05--0.72\,s (a 42--240$\times$ conditioning speedup).
                The 3D encoder is trained via proxy-latent distillation followed by end-to-end fine-tuning on real videos through the frozen DiT.
            }
            \label{fig:overview}
        \end{center}
        \vspace{4pt}
    }
    {}
    {\PackageError{teaser}{Failed to insert teaser}{}}
\makeatother

\begin{document}
\maketitle

\section{Introduction}
\label{sec:intro}

Video diffusion transformers (DiTs)~\citep{peebles2023dit,minimaxh3_2026,lynnrealomni2026} generate realistic videos from text, yet text prompts remain ambiguous when specifying exact 3D layout and motion.
To control multi-object trajectories, 3D occlusions, camera motion, and multi-shot cuts, recent code-to-video frameworks, such as \textsc{CodeV}~\citep{codev2026}, \textsc{Program2Video}~\citep{program2video2026}, \textsc{Video-Coder}~\citep{videocoder2026}, \textsc{ClayBench}~\citep{claybench2026}, \textsc{Code Video Model}~\citep{codevideomodel2026}, and \textsc{CoDeR}~\citep{coder2026}, use executable 3D scene programs (Blender, Three.js, or visual DSLs) as precise scene blueprints.

Existing 3D-controllable video generation methods fall into two main paradigms (Figure~\ref{fig:overview}, Table~\ref{tab:paradigm_compare}):

\paragraph{Sparse trajectory adapters.}
Methods such as \textsc{3DTrajMaster}~\citep{fu20253dtrajmaster}, \textsc{Tora}~\citep{zhang2025tora}, and \textsc{CameraCtrl}~\citep{he2025cameractrl} avoid external rendering by injecting sparse 2D or 3D trajectories into DiT layers.
However, sparse tracks cannot express full 3D scenes (props, camera lenses, perspective layouts, or multi-shot cuts), and modifying DiT weights on synthetic renders risks degrading visual quality and prevents direct reuse across backbones.

\paragraph{Proxy-video pipelines.}
Recent code-to-video systems~\citep{codev2026,program2video2026,videocoder2026,claybench2026} execute 3D code in an external renderer to produce a textureless 3D proxy video, encode it with a video VAE, and feed it into a reference-to-video (Ref2V) model.
This proxy-video pipeline has three limitations:
(1)~heavy external rendering and video VAE encoding overhead on every edit;
(2)~a domain gap between synthetic proxies and real video, where shaded 3D renders leak synthetic CG appearance into generated videos whereas flat textureless proxies erase background optical flow needed for camera motion; and
(3)~a quality ceiling bounded by the rendered proxy without end-to-end adaptation on real videos.

In view of these limitations, we ask whether a DiT can generate a video directly through its understanding of code rather than a 3D proxy. We thus present \method{}, a new \textbf{pro}xy-\textbf{f}ree D\textbf{iT}-based code-to-video generation paradigm that removes external 3D rendering and reference VAE encoding at inference without updating the backbone DiT.
Rather than passing raw code to a text encoder or rendering proxy frames, \method{} compiles 3D scene code (Blender or Three.js) into per-frame geometry, scene attributes, and a 3D floor grid that supplies texture-free camera parallax.
A 3D encoder, trained via proxy-latent distillation followed by end-to-end fine-tuning on real videos, maps these features directly into the frozen backbone's reference latent space.
Across public benchmarks and multi-shot scenes, \method{} cuts conditioning latency by 42--240$\times$ over textureless 3D proxies and end-to-end latency by 1.11--1.57$\times$ (up to 1.96--2.12$\times$ with early-step injection), while matching or surpassing rendered 3D proxies with frozen DiT weights.

\section{Related Work}
\label{sec:related}

Table~\ref{tab:paradigm_compare} compares \method{} against existing controllable video generation paradigms across render-free inference, frozen-DiT preservation, real-video fine-tuning, and cross-backbone portability.

\begin{table*}[t]
\centering
\small
\setlength{\tabcolsep}{5pt}
\begin{tabularx}{\textwidth}{@{}Xcccc@{}}
\toprule
\textbf{Paradigm \& Representative Works} & \makecell{\textbf{Render-}\\\textbf{Free}} & \makecell{\textbf{Frozen}\\\textbf{DiT}} & \makecell{\textbf{Real-Video}\\\textbf{FT}} & \makecell{\textbf{Zero-Shot}\\\textbf{Transfer}} \\
\midrule
Code-to-Clay (\textsc{CodeV}, \textsc{Video-Coder}, \textsc{ClayBench}, \textsc{CVM}) & $\times$ (3D eng.) & $\checkmark$ / Part. & $\times$ & $\checkmark$ (pixels) \\
Compiled Control + LoRA (\textsc{Program2Video}) & $\times$ (Raster.) & $\times$ (LoRA) & $\times$ & $\times$ \\
Neural Proxy Shading (\textsc{DaS}, \textsc{PlayRender}, \textsc{WorldRender}) & $\times$ (Proxy) & $\times$ (FT) & $\times$ & $\times$ \\
Intrusive Sparse Tracks (\textsc{3DTrajMaster}, \textsc{Tora}, \textsc{CameraCtrl}) & $\checkmark$ (sparse) & $\times$ (DiT) & $\checkmark$ (mod.\ DiT) & $\times$ \\
\midrule
\textbf{\method{} (Ours: Proxy-Free Code-to-Video)} & \textbf{$\checkmark$ (3D code)} & \textbf{$\checkmark$ (frozen)} & \textbf{$\checkmark$ (end-to-end)} & \textbf{$\checkmark$ (cross-DiT)} \\
\bottomrule
\end{tabularx}
\caption{Comparison of 3D controllable video generation paradigms. \method{} eliminates proxy rendering at inference for full 3D scene code while keeping the DiT frozen and supporting end-to-end real-video fine-tuning.}
\label{tab:paradigm_compare}
\end{table*}

\paragraph{Code-to-Proxy-to-Video Generation.}
Recent frameworks use executable code as a scene blueprint for video diffusion: \textsc{CodeV}~\citep{codev2026} pairs Three.js scripts with a proxy renderer, \textsc{Program2Video}~\citep{program2video2026} renders a visual DSL into control videos for LoRA-tuned DiTs, \textsc{Video-Coder}~\citep{videocoder2026} trains Blender code agents, \textsc{VideoRSI}~\citep{videorsi2026} verifies 4D programs, \textsc{CoDeR}~\citep{coder2026} builds code-driven 3D scenes, \textsc{Code Video Model}~\citep{codevideomodel2026} injects rendered proxies during early denoising steps, and \textsc{ClayBench}~\citep{claybench2026} evaluates proxy-conditioned video quality.
\textsc{Code2Video}~\citep{code2video2025} runs Manim for 2D animations without photorealistic diffusion.
Unlike these code-to-video systems, \method{} removes external proxy rendering and reference VAE encoding at inference and surpasses rendered proxies through end-to-end real-video fine-tuning.

\paragraph{Neural Shading and Proxy-Conditioned Diffusion.}
Works such as \textsc{Diffusion as Shader}~\citep{das2025}, \textsc{PlayRender}~\citep{playrender2026}, \textsc{WorldRender}~\citep{worldrender2026}, \textsc{Shape-for-Motion}~\citep{shapeformotion2025}, \textsc{ProxyUp}~\citep{proxyup2026}, and \textsc{Proxy2World}~\citep{proxy2world2026} condition diffusion on rendered 3D point tracks, meshes, or game-engine proxies, while \textsc{NeurCo}~\citep{neurco2026} optimizes prompts and operators for frozen video models.
\method{} instead compiles 3D programs directly into the video VAE reference latent space.

\paragraph{Sparse Trajectory and Camera Control.}
Existing 2D/3D track and camera controllers, including \textsc{LVD}~\citep{lvd2024}, \textsc{VideoDirectorGPT}~\citep{videodirectorgpt2024}, \textsc{Boximator}~\citep{wang2024boximator}, \textsc{Tora}~\citep{zhang2025tora}, \textsc{TrajAttn}~\citep{trajattn2025}, \textsc{MotionCtrl}~\citep{wang2024motionctrl}, \textsc{CameraCtrl}~\citep{he2025cameractrl}, \textsc{ReCamMaster}~\citep{recammaster2025}, and \textsc{GEN3C}~\citep{gen3c2025}, either restrict inputs to sparse 2D/camera cues or modify backbone weights.
Most closely related, \textsc{3DTrajMaster}~\citep{fu20253dtrajmaster} inserts gated self-attention injectors into CogVideoX trained on Unreal Engine renders, requiring a domain adaptor and annealed sampling to mitigate sim-to-real degradation.
\method{} takes full 3D scene scripts, keeps the DiT frozen, and fine-tunes end-to-end on real videos.

\section{Method}
\label{sec:method}

\ifarxiv\else
\begin{figure*}[t]
\centering
\includegraphics[width=\textwidth]{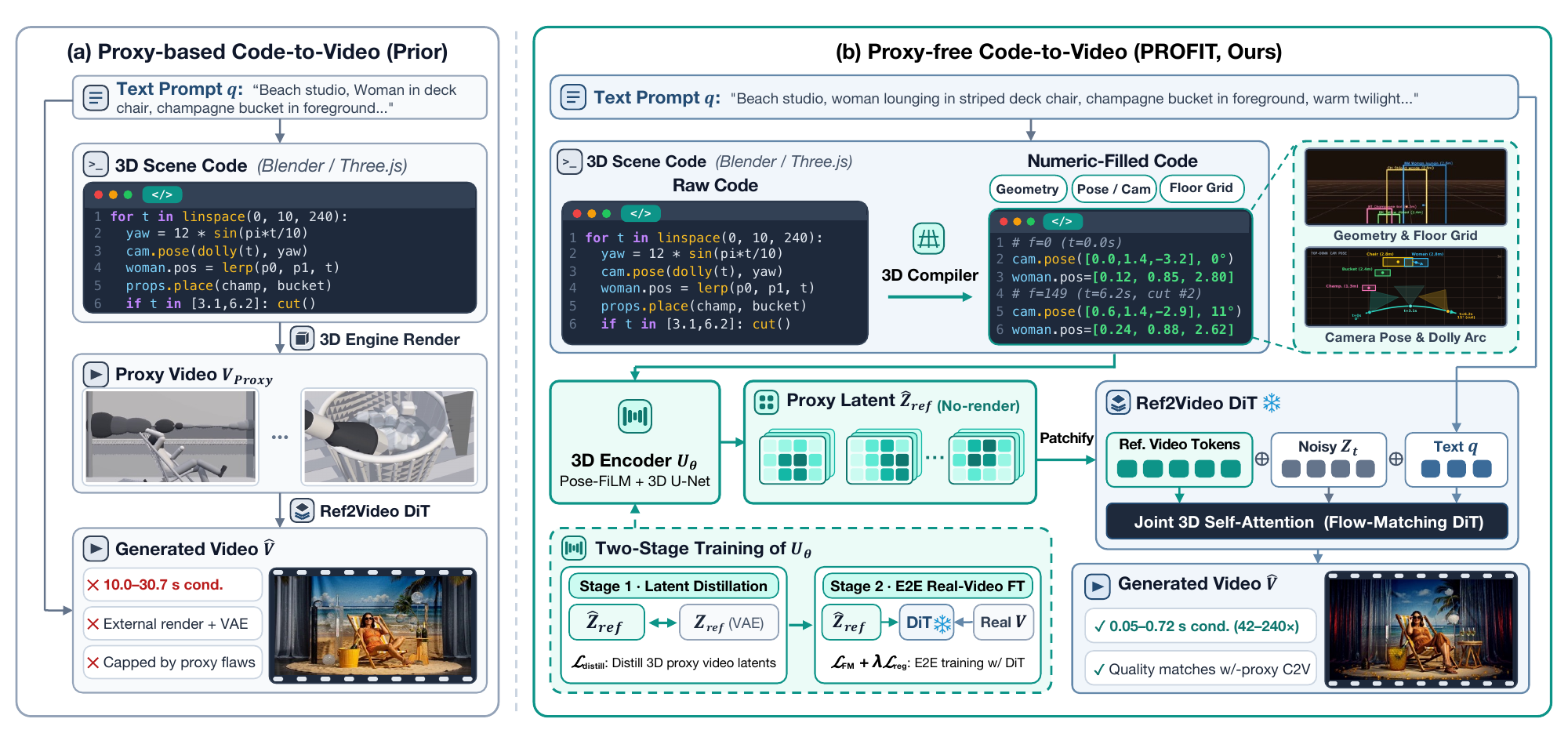}
\caption{Comparison of (a) Proxy-based Code-to-Video vs.\ (b) Proxy-free Code-to-Video (\method{}). Starting from a text prompt $q$, an LLM or user authors executable 3D scene code. Conventional pipelines (left) invoke an external 3D rendering engine and video VAE to construct reference latents (10.0--30.7\,s conditioning time per clip on a single GPU). \method{} (right) compiles 3D scene code into per-frame geometry, camera pose, and 3D floor-grid features, mapping them through a 3D encoder $\mathcal{U}_\theta$ directly into the frozen Ref2V DiT's reference latent space in 0.05--0.72\,s (a 42--240$\times$ conditioning speedup). The 3D encoder is trained via proxy-latent distillation followed by end-to-end fine-tuning on real videos through the frozen DiT.}
\label{fig:overview}
\end{figure*}
\fi

\subsection{Preliminaries and PROFIT}
\label{sec:problem}
\paragraph{Preliminaries.}
Modern reference-to-video (Ref2V) diffusion transformers $v_\phi$~\citep{minimaxh3_2026,lynnrealomni2026} synthesize a target video conditioned on a text prompt $q$ and a reference video $\vect{V}_{\text{ref}}$.
In conventional code-to-video pipelines, a 3D scene program $P_{\text{3D}}$ (e.g., Blender or Three.js) is first executed in an external graphics engine $\mathcal{R}$ to render a textureless proxy video $\vect{V}_{\text{proxy}}$, which a video VAE encoder $\mathcal{E}_{\text{VAE}}$ compresses into normalized reference latents $\vect{Z}_{\text{ref}} \in \R^{C \times T \times H \times W}$:
\begin{align}
\vect{V}_{\text{proxy}} &= \mathcal{R}(P_{\text{3D}}), \qquad
\vect{Z}_{\text{ref}} = \mathcal{E}_{\text{VAE}}(\vect{V}_{\text{proxy}}), \label{eq:proxy_enc} \\
\hat{\vect{V}} &= \mathcal{D}_{\text{VAE}}\!\big(\mathcal{S}_\phi(q, \vect{Z}_{\text{ref}})\big), \label{eq:proxy_gen}
\end{align}
where $\mathcal{S}_\phi$ denotes reverse diffusion sampling with the frozen Ref2V DiT $v_\phi$, $\mathcal{D}_{\text{VAE}}$ is the video VAE decoder, and sampled frames of $\vect{V}_{\text{proxy}}$ may optionally accompany $q$ in a multimodal text encoder.

\paragraph{Proxy-Free Code-to-Video Generation.}
Given $(q, P_{\text{3D}})$, \emph{proxy-free code-to-video generation} removes external 3D rendering $\mathcal{R}$ and reference VAE encoding $\mathcal{E}_{\text{VAE}}$ at inference while keeping the DiT parameters $\phi$ frozen.
Observing that the reference latent $\vect{Z}_{\text{ref}}$ governs 3D motion and occlusion geometry while $q$ specifies appearance, we train an encoder $E_\theta$ that maps $P_{\text{3D}}$ directly into the backbone's reference latent space (without passing reference frames to the text encoder):
\begin{align}
\hat{\vect{Z}}_{\text{ref}} &= E_\theta(P_{\text{3D}}) \in \R^{C \times T \times H \times W}, \label{eq:pf_enc} \\
\hat{\vect{V}} &= \mathcal{D}_{\text{VAE}}\!\big(\mathcal{S}_\phi(q, \hat{\vect{Z}}_{\text{ref}})\big). \label{eq:pf_gen}
\end{align}

\subsection{3D Scene Compiler and Encoder}
\label{sec:compiler}
Mapping 3D scene code $P_{\text{3D}}$ directly to reference latents $\hat{\vect{Z}}_{\text{ref}}$ faces three challenges:
(1)~text encoders struggle to translate raw coordinates in code into dense 3D layouts over time;
(2)~shaded 3D renders leak synthetic CG appearance into generated video; and
(3)~removing textures leaves a blank background with zero optical flow, weakening camera motion.
We therefore decompose $E_\theta = \mathcal{U}_\theta \circ \mathcal{C}$ into a rule-based compiler $\mathcal{C}$ and a 3D encoder $\mathcal{U}_\theta$.

\paragraph{3D Scene Compilation ($\mathcal{C}$).}
Given $P_{\text{3D}}$, $\mathcal{C}$ projects the 3D scene onto the $(T, H, W)$ latent grid (channel details in Appendix~\ref{sec:appendix}):
\begin{equation}
(\vect{G}_{\text{geom}}, \vect{G}_{\text{attr}}, \vect{G}_{\text{grid}}, \vect{A}, \vect{H}) = \mathcal{C}(P_{\text{3D}}),
\label{eq:compile}
\end{equation}
where $\vect{A} \in \mathbb{Z}^{T \times H \times W}$ stores per-voxel object category IDs, $\vect{H} \in \R^{6 \times T \times H \times W}$ stores camera pose, and the three feature streams are:
\begin{itemize}
    \item \emph{3D Geometry ($\vect{G}_{\text{geom}}$):} Projected object bounds, depth, 2D velocity, foreground mask $m_{\text{fg}}$, and camera extrinsics and intrinsics.
    \item \emph{Scene Attributes ($\vect{G}_{\text{attr}}$):} Parsed directly from Blender and Three.js scripts without a renderer: background, lighting, and fog values, object and prop colors, static prop depth, and shot-cut indicators.
    \item \emph{3D Floor Grid ($\vect{G}_{\text{grid}}$):} Projected 3D floor lines, depth landmarks, horizon markers, and foreground depth masks, providing texture-free optical flow for camera motion.
\end{itemize}
Concatenating the streams yields:
\begin{equation}
\vect{G} = \big[\vect{G}_{\text{geom}};\,\vect{G}_{\text{attr}};\,\vect{G}_{\text{grid}}\big] \in \R^{C_{\text{in}} \times T \times H \times W},
\label{eq:concat}
\end{equation}
reducing to $[\vect{G}_{\text{geom}};\,\vect{G}_{\text{grid}}]$ when scene-level attributes are absent.

\paragraph{Pose-Modulated 3D Encoding ($\mathcal{U}_\theta$).}
Object category embeddings are conditioned on camera pose via FiLM~\citep{perez2018film}, where linear projections $\gamma(\vect{H})$ and $\beta(\vect{H})$ apply channel-wise scale and shift, and concatenated with $\vect{G}$.
A 3D U-Net $\mathcal{U}_\theta$ maps the fused tensor into reference latent space:
\begin{align}
\tilde{\vect{A}} &= \big(1 + \gamma(\vect{H})\big) \odot \text{Emb}(\vect{A}) + \beta(\vect{H}), \label{eq:film} \\
\hat{\vect{Z}}_{\text{ref}} &= \mathcal{U}_\theta\!\big([\vect{G};\,\tilde{\vect{A}}]\big) \in \R^{C \times T \times H \times W}. \label{eq:unet_io}
\end{align}

\subsection{Two-Stage Training}
\label{sec:training}

\paragraph{Proxy-Latent Distillation.}
We first train $E_\theta$ from scratch against video VAE latents $\vect{Z}_{\text{grid}} = \mathcal{E}_{\text{VAE}}(\vect{V}_{\text{grid}})$ of a textureless 3D proxy.
To prevent bright proxy colors from bleeding into generated subjects, $\vect{V}_{\text{grid}}$ renders subjects as neutral-gray silhouettes over the 3D floor grid.
With normalized error $\vect{e} = (\hat{\vect{Z}}_{\text{ref}} - \vect{Z}_{\text{grid}})/\vect{\sigma}$ and foreground weights $w(m_{\text{fg}})$, we minimize:
\begin{align}
\mathcal{L}_{\text{dist}}(\theta) &= \mathcal{L}_{\text{rec}}^{w}(\vect{e}) + \lambda_{\text{fg}}(1 - \cos_{\text{fg}}) \nonumber \\
&\quad + \mathcal{L}_{\text{temp}}(\Delta_t \hat{\vect{Z}}_{\text{ref}}, \Delta_t \vect{Z}_{\text{grid}}) \nonumber \\
&\quad + \lambda_{\text{sp}}\|\nabla_{xy} \vect{e}\|_1,
\label{eq:s1_loss}
\end{align}
where $\mathcal{L}_{\text{rec}}^{w}$ combines weighted $\ell_1$ and $\ell_2$ reconstruction, $\cos_{\text{fg}}$ aligns foreground direction, $\mathcal{L}_{\text{temp}}$ matches temporal differences $\Delta_t$, and $\nabla_{xy}$ preserves spatial edges (weights in Appendix~\ref{sec:appendix}).

\paragraph{End-to-End Real-Video Fine-Tuning.}
To go beyond the quality ceiling of synthetic proxies, we fine-tune $\theta$ end-to-end on real videos $\vect{V}_{\text{real}}$ through the frozen Ref2V DiT $v_\phi$, with $L_2$ latent regularization toward the distilled prediction $\hat{\vect{Z}}_{\text{dist}}$.
Given $\vect{Z}_{\text{real}} = \mathcal{E}_{\text{VAE}}(\vect{V}_{\text{real}})$, noise $\epsilon \sim \mathcal{N}(\vect{0}, \vect{I})$, and noisy state $\vect{Z}_{\text{real}}^{(t)} = (1-t)\vect{Z}_{\text{real}} + t\epsilon$ with target velocity $\vect{u} = \epsilon - \vect{Z}_{\text{real}}$~\citep{lipman2023flow}, we optimize:
\begin{align}
\mathcal{L}_{\text{FT}}(\theta) &= \mathbb{E}_{t,\epsilon}\!\Big[
  \big\|v_\phi(\vect{Z}_{\text{real}}^{(t)}, t, q, \hat{\vect{Z}}_\theta) \nonumber \\
&\qquad\quad - \vect{u}\big\|_2^2\Big] \nonumber \\
&\quad + \lambda_{\text{reg}}\|\hat{\vect{Z}}_\theta - \hat{\vect{Z}}_{\text{dist}}\|_2^2,
\label{eq:s2_loss}
\end{align}
where $\hat{\vect{Z}}_\theta = E_\theta(P_{\text{3D}})$.
Latent regularization keeps $\hat{\vect{Z}}_\theta$ close to the backbone's reference latent space while adapting predicted latents to real videos, enabling pure-code conditioning to match or surpass rendered 3D proxies without updating $\phi$.

\section{Experiments}
\label{sec:results}

We evaluate \method{} on two Ref2V backbones, \textsc{MiniMax-H3 Turbo}~\citep{minimaxh3_2026} and \textsc{LynnReal-Omni}~\citep{lynnrealomni2026}, across two levels of 3D scene complexity: Easy Tier (Section~\ref{sec:easy_tier}) and Hard Tier (Section~\ref{sec:hard_tier}).

\subsection{Easy Tier: Fundamental 3D Modeling}
\label{sec:easy_tier}

\begin{table*}[t]
\centering
\ifarxiv\scriptsize\else\footnotesize\fi
\setlength{\tabcolsep}{\ifarxiv 2.1pt\else 2.0pt\fi}
\begin{tabular}{@{}llcccccccccccc@{}}
\toprule
& & \multicolumn{2}{c}{\textbf{Time\down~(s)}} & \multicolumn{3}{c}{\textbf{T2V-CompBench}} & \multicolumn{2}{c}{\textbf{Physion}} & \multicolumn{2}{c}{\textbf{MoveBench}} & \multicolumn{3}{c}{\textbf{VBench}} \\
\cmidrule(lr){3-4} \cmidrule(lr){5-7} \cmidrule(lr){8-9} \cmidrule(lr){10-11} \cmidrule(lr){12-14}
\textbf{Backbone} & \textbf{Method} & \textbf{E2E} & \textbf{Cond.} & \textbf{Spat\up} & \textbf{Mot\up} & \textbf{CB01\up} & \textbf{IoU\up} & \textbf{Acc\up} & \textbf{EPE\down} & \textbf{IoU\up} & \textbf{ImgQ\up} & \textbf{AesQ\up} & \textbf{MotS\up} \\
\midrule
\multirow{7}{*}{\makecell[l]{\textsc{MiniMax-}\\\textsc{H3 Turbo}}}
& Native & \cellcolor{lo!3}24.0 & -- & \cellcolor{hi!3}0.642 & \cellcolor{hi!3}0.458 & \cellcolor{hi!3}0.648 & \cellcolor{hi!3}0.064 & \cellcolor{hi!24}0.838 & \cellcolor{lo!23}4.49 & \cellcolor{hi!3}0.410 & \cellcolor{hi!3}0.583 & \cellcolor{hi!10}0.618 & \cellcolor{hi!24}0.993 \\
& PE + Code & \cellcolor{lo!3}24.0 & \cellcolor{lo!3}0.03 & \cellcolor{hi!3}0.642 & \cellcolor{hi!9}0.492 & \cellcolor{hi!13}0.674 & \cellcolor{hi!4}0.068 & \cellcolor{hi!8}0.600 & \cellcolor{lo!24}4.55 & \cellcolor{hi!3}0.408 & \cellcolor{hi!11}0.616 & \cellcolor{hi!24}0.624 & \cellcolor{hi!3}0.992 \\
& 3D Proxy & \cellcolor{lo!24}64.4 & \cellcolor{lo!24}12.43 & \cellcolor{hi!19}0.681 & \cellcolor{hi!24}0.576 & \cellcolor{hi!20}0.691 & \cellcolor{hi!20}0.177 & \cellcolor{hi!3}0.525 & \cellcolor{lo!3}3.44 & \cellcolor{hi!24}0.547 & \cellcolor{hi!24}0.666 & \cellcolor{hi!5}0.616 & \cellcolor{hi!12}0.992 \\
& \textbf{\method{} Distill} & \cellcolor{lo!18}52.1 & \cellcolor{lo!3}0.05 & \cellcolor{hi!21}0.687 & \cellcolor{hi!24}0.574 & \cellcolor{hi!22}0.698 & \cellcolor{hi!24}0.207 & \cellcolor{hi!10}0.631 & \cellcolor{lo!4}3.51 & \cellcolor{hi!24}0.548 & \cellcolor{hi!23}0.665 & \cellcolor{hi!5}0.616 & \cellcolor{hi!9}0.992 \\
& \textbf{\method{} E2E FT} & \cellcolor{lo!18}52.1 & \cellcolor{lo!3}0.05 & \cellcolor{hi!23}0.691 & \cellcolor{hi!21}0.557 & \cellcolor{hi!19}0.689 & \cellcolor{hi!22}0.190 & \cellcolor{hi!10}0.631 & \cellcolor{lo!5}3.53 & \cellcolor{hi!22}0.537 & \cellcolor{hi!23}0.666 & \cellcolor{hi!8}0.617 & \cellcolor{hi!9}0.992 \\
\cmidrule{2-14}
& CodeVideoModel & \cellcolor{lo!14}45.2 & \cellcolor{lo!24}12.43 & \cellcolor{hi!16}0.674 & \cellcolor{hi!20}0.551 & \cellcolor{hi!24}0.702 & \cellcolor{hi!17}0.162 & \cellcolor{hi!3}0.525 & \cellcolor{lo!5}3.52 & \cellcolor{hi!22}0.532 & \cellcolor{hi!24}0.668 & \cellcolor{hi!3}0.615 & \cellcolor{hi!12}0.992 \\
& \hspace{0.6em}\textbf{+ \method{}} & \cellcolor{lo!8}32.8 & \cellcolor{lo!3}0.05 & \cellcolor{hi!24}0.694 & \cellcolor{hi!20}0.554 & \cellcolor{hi!23}0.699 & \cellcolor{hi!20}0.181 & \cellcolor{hi!13}0.669 & \cellcolor{lo!6}3.59 & \cellcolor{hi!23}0.541 & \cellcolor{hi!23}0.665 & \cellcolor{hi!3}0.615 & \cellcolor{hi!3}0.992 \\
\midrule
\multirow{7}{*}{\makecell[l]{\textsc{LynnReal-}\\\textsc{Omni}}}
& Native & \cellcolor{lo!3}14.6 & -- & \cellcolor{hi!11}0.651 & \cellcolor{hi!3}0.421 & \cellcolor{hi!3}0.633 & \cellcolor{hi!3}0.100 & \cellcolor{hi!3}0.625 & \cellcolor{lo!22}4.56 & \cellcolor{hi!4}0.407 & \cellcolor{hi!6}0.735 & \cellcolor{hi!3}0.609 & \cellcolor{hi!14}0.984 \\
& PE + Code & \cellcolor{lo!4}15.5 & \cellcolor{lo!3}0.03 & \cellcolor{hi!3}0.625 & \cellcolor{hi!4}0.430 & \cellcolor{hi!8}0.650 & \cellcolor{hi!7}0.144 & \cellcolor{hi!13}0.706 & \cellcolor{lo!24}4.66 & \cellcolor{hi!3}0.399 & \cellcolor{hi!21}0.740 & \cellcolor{hi!3}0.609 & \cellcolor{hi!3}0.981 \\
& 3D Proxy & \cellcolor{lo!24}46.1 & \cellcolor{lo!24}12.43 & \cellcolor{hi!24}0.692 & \cellcolor{hi!24}0.579 & \cellcolor{hi!24}0.712 & \cellcolor{hi!19}0.276 & \cellcolor{hi!22}0.781 & \cellcolor{lo!4}3.71 & \cellcolor{hi!24}0.601 & \cellcolor{hi!12}0.737 & \cellcolor{hi!10}0.611 & \cellcolor{hi!20}0.986 \\
& \textbf{\method{} Distill} & \cellcolor{lo!16}33.8 & \cellcolor{lo!3}0.05 & \cellcolor{hi!18}0.673 & \cellcolor{hi!19}0.543 & \cellcolor{hi!17}0.686 & \cellcolor{hi!17}0.252 & \cellcolor{hi!24}0.800 & \cellcolor{lo!3}3.66 & \cellcolor{hi!23}0.597 & \cellcolor{hi!3}0.734 & \cellcolor{hi!24}0.615 & \cellcolor{hi!24}0.987 \\
& \textbf{\method{} E2E FT} & \cellcolor{lo!16}33.8 & \cellcolor{lo!3}0.05 & \cellcolor{hi!18}0.674 & \cellcolor{hi!18}0.532 & \cellcolor{hi!17}0.686 & \cellcolor{hi!18}0.259 & \cellcolor{hi!13}0.706 & \cellcolor{lo!3}3.65 & \cellcolor{hi!24}0.603 & \cellcolor{hi!9}0.736 & \cellcolor{hi!10}0.611 & \cellcolor{hi!24}0.987 \\
\cmidrule{2-14}
& CodeVideoModel & \cellcolor{lo!16}34.1 & \cellcolor{lo!24}12.43 & \cellcolor{hi!20}0.680 & \cellcolor{hi!20}0.551 & \cellcolor{hi!20}0.697 & \cellcolor{hi!24}0.328 & \cellcolor{hi!24}0.800 & \cellcolor{lo!5}3.75 & \cellcolor{hi!21}0.577 & \cellcolor{hi!24}0.741 & \cellcolor{hi!3}0.609 & \cellcolor{hi!17}0.985 \\
& \hspace{0.6em}\textbf{+ \method{}} & \cellcolor{lo!8}21.7 & \cellcolor{lo!3}0.05 & \cellcolor{hi!21}0.681 & \cellcolor{hi!22}0.565 & \cellcolor{hi!20}0.697 & \cellcolor{hi!16}0.244 & \cellcolor{hi!16}0.731 & \cellcolor{lo!4}3.71 & \cellcolor{hi!22}0.581 & \cellcolor{hi!6}0.735 & \cellcolor{hi!17}0.613 & \cellcolor{hi!20}0.986 \\
\bottomrule
\end{tabular}
\caption{Easy-Tier evaluation using Blender 3D scene scripts across two backbones. \textit{Time} reports mean per-clip end-to-end generation latency (\textit{E2E}) and 3D conditioning latency (\textit{Cond.}) on a single GPU. ``\textit{+ \method{}}'' replaces \textsc{CodeVideoModel}'s rendering and VAE frontend with our proxy-free encoder. \method{} cuts conditioning latency by 240$\times$ and end-to-end latency by 1.24--1.57$\times$ (1.96--2.12$\times$ vs.\ 3D Proxy with early-step injection) while outperforming native and text-only code baselines and matching or surpassing rendered 3D proxies.}
\label{tab:easy_278}
\ifarxiv\else\vspace{-4pt}\fi
\end{table*}

\paragraph{Benchmarks.}
We evaluate on four public video generation benchmarks covering compositional control, 3D rigid-body physics, trajectory following, and visual quality: \textsc{T2V-CompBench}~\citep{sun2025t2vcompbench}, \textsc{Physion}~\citep{bear2021physion}, \textsc{MoveBench}~\citep{movebench2025}, and \textsc{VBench}~\citep{vbench2024}.

\paragraph{Baselines.}
All code-conditioned methods share the same frozen video backbone and Blender scene script: \textsc{Gemma-4-12B} authors a \textit{primitive}-based (simple 3D shapes such as cubes, spheres, and cylinders) Blender script specifying object meshes, keyframed poses, and camera motion (Appendix~\ref{sec:prompt_templates}), while \textsc{Physion} and \textsc{MoveBench} (evaluating script-conditioned trajectory and contact controllability) build scripts from benchmark physics trajectories and 2D point tracks unprojected onto a fixed depth plane, respectively.
We compare \method{} against four baselines.
\textbf{Native} runs direct text-to-video generation from the enhanced text prompt using the same Ref2V backbone without reference input.
\textbf{PE + Code} appends the compiled 3D scene summary to the enhanced text prompt as text without any reference video latent, testing whether text alone can carry 3D control.
\textbf{CodeVideoModel}~\citep{codevideomodel2026} uses early-step proxy conditioning: it renders the textureless 3D proxy video, encodes it with the video VAE, injects the reference tokens only during the first 25\% of denoising steps, and runs text-only denoising thereafter.
\textbf{3D Proxy} renders each Blender script with simple 3D meshes over a 3D floor grid, encodes it with the frozen video VAE, and injects it across all denoising steps.
Because \method{} outputs standard reference latents, we also evaluate \textbf{+ \method{}}, which replaces \textsc{CodeVideoModel}'s rendering and VAE frontend with our Stage-1 encoder under identical early-25\% injection.

\paragraph{Training Setup.}
We curate a training set from \textsc{PE-Video}~\citep{bolya2025perception} and \textsc{HOT3D}~\citep{banerjee2025hot3d}, converting ground-truth 3D annotations or estimated object tracks, depth, and camera motion into Blender scripts.
Each script is rendered into a textureless 3D proxy video and encoded by the backbone's frozen video VAE to form distillation targets.
We train a separate 3D encoder for each backbone following Section~\ref{sec:training}.

\paragraph{Metrics.}
Table~\ref{tab:easy_278} abbreviates the following metrics: Spatial Relationship (Spat), Motion Binding (Mot), and the normalized three-category composite average including Action Binding (CB01) on \textsc{T2V-CompBench}; object bounding-box overlap (IoU) and physical contact accuracy (Acc) across all eight scenarios of \textsc{Physion}; trajectory endpoint error (EPE) and bounding-box overlap (IoU) on \textsc{MoveBench}; and Image Quality (ImgQ), Aesthetic Quality (AesQ), and Motion Smoothness (MotS) on \textsc{VBench}.

\paragraph{Results.}
Table~\ref{tab:easy_278} shows consistent gains in efficiency and 3D control across both backbones.
\method{} accelerates Easy-Tier conditioning by 240$\times$ over textureless 3D proxies, where the frozen video VAE alone accounts for 69.5\% of the proxy cost.
This yields 1.24--1.36$\times$ end-to-end speedup over 3D Proxy, while pairing proxy-free encoding with early-step injection (\textbf{+ \method{}}) cuts end-to-end latency by 1.38--1.57$\times$ over \textsc{CodeVideoModel} and 1.96--2.12$\times$ over 3D Proxy.
On quality, \method{} variants yield large gains over native generation across every benchmark: compositional scores rise by +0.050 to +0.064 (\textbf{Distill} lifts motion binding by +0.116 on \textsc{MiniMax-H3 Turbo} and \textbf{+ \method{}} by +0.144 on \textsc{LynnReal-Omni}), \textsc{Physion} object bounding-box overlap rises by 2.6$\times$ (\textbf{E2E FT}) to 3.2$\times$ (\textbf{Distill}, matching \textsc{CodeVideoModel} at 0.800 contact accuracy on \textsc{LynnReal-Omni}), and \textsc{MoveBench} overlap rises by +0.138 (\textbf{Distill}) to +0.196 (\textbf{E2E FT}), cutting endpoint error by 0.91--0.98\,px.
On \textsc{VBench}, \textbf{E2E FT} raises image quality by +0.083 over native on \textsc{MiniMax-H3 Turbo}, while \textbf{Distill} achieves top aesthetic quality and motion smoothness on \textsc{LynnReal-Omni}.
Replacing \textsc{CodeVideoModel}'s proxy frontend with \method{} matches or surpasses \textsc{CodeVideoModel} on spatial relationships, motion binding, and \textsc{MoveBench} overlap on both backbones while cutting end-to-end latency by 1.38--1.57$\times$.
By contrast, appending compiled code as text tokens consistently trails proxy-guided control on motion binding, \textsc{Physion}, and \textsc{MoveBench}.

\subsection{Hard Tier: Asset-Based Production 3D Modeling}
\label{sec:hard_tier}

\paragraph{Benchmarks.}
Unlike the simple geometric scenes in Easy Tier, we curate a complex 3D-modeled real-video dataset built with dedicated 3D asset libraries.
Each scene pairs a real video with a Blender or Three.js script containing articulated multi-character meshes, static props, architectural environments, variable camera lenses, and multi-shot cuts.

\paragraph{Baselines and Training Setup.}
We evaluate the same four baselines and \textbf{+ \method{}} under the same training protocol as in Easy Tier, except that 3D scene programs use asset-based Blender and Three.js meshes and clips span 5\,s, 10\,s, and 15\,s jointly during training.

\paragraph{Metrics.}
We evaluate generated videos along three axes in Table~\ref{tab:hard_biz64}: (a) motion and structural alignment against ground-truth real videos via RAFT optical flow~\citep{teed2020raft}, reporting flow endpoint error (Flow EPE), dense flow cosine (Flow Cos), camera-motion cosine (Cam.\ Cos), and Sobel structural correlation (Struct.\ Corr);
(b) fidelity to the 3D Proxy-conditioned reference video under identical prompt and seed, measured by CLIP similarity (CLIP Sim) and DINO similarity (DINO Sim);
and (c) perceptual visual quality and temporal naturalness via \textsc{VBench} Image Quality (ImgQ), Aesthetic Quality (AesQ), and Motion Smoothness (MotS).

\begin{table*}[t]
\centering
\ifarxiv\scriptsize\else\footnotesize\fi
\setlength{\tabcolsep}{\ifarxiv 1.8pt\else 1.6pt\fi}
\begin{tabular}{@{}llccccccccccc@{}}
\toprule
& & \multicolumn{2}{c}{\textbf{Time\down~(s)}} & \multicolumn{4}{c}{\textbf{vs.\ Real GT Video}} & \multicolumn{2}{c}{\textbf{vs.\ 3D Proxy}} & \multicolumn{3}{c}{\textbf{VBench}} \\
\cmidrule(lr){3-4} \cmidrule(lr){5-8} \cmidrule(lr){9-10} \cmidrule(lr){11-13}
\textbf{Backbone} & \textbf{Method} & \textbf{E2E} & \textbf{Cond.} & \makecell{\textbf{Flow}\\\textbf{EPE\down}} & \makecell{\textbf{Flow}\\\textbf{Cos\up}} & \makecell{\textbf{Cam.}\\\textbf{Cos\up}} & \makecell{\textbf{Struct.}\\\textbf{Corr\up}} & \makecell{\textbf{CLIP}\\\textbf{Sim\up}} & \makecell{\textbf{DINO}\\\textbf{Sim\up}} & \textbf{ImgQ\up} & \textbf{AesQ\up} & \textbf{MotS\up} \\
\midrule
\multirow{7}{*}{\makecell[l]{\textsc{MiniMax-}\\\textsc{H3 Turbo}}}
& Native & \cellcolor{lo!3}60.7 & -- & \cellcolor{lo!24}33.32 & \cellcolor{hi!3}0.0849 & \cellcolor{hi!3}0.0743 & \cellcolor{hi!16}0.0770 & \cellcolor{hi!4}0.806 & \cellcolor{hi!4}0.611 & \cellcolor{hi!3}0.585 & \cellcolor{hi!3}0.533 & \cellcolor{hi!3}0.988 \\
& PE + Code & \cellcolor{lo!3}61.1 & \cellcolor{lo!3}0.38 & \cellcolor{lo!22}32.75 & \cellcolor{hi!11}0.1051 & \cellcolor{hi!24}0.1044 & \cellcolor{hi!24}0.0816 & \cellcolor{hi!3}0.799 & \cellcolor{hi!3}0.602 & \cellcolor{hi!10}0.606 & \cellcolor{hi!20}0.538 & \cellcolor{hi!14}0.989 \\
& 3D Proxy & \cellcolor{lo!24}182.4 & \cellcolor{lo!24}17.95 & \cellcolor{lo!5}27.02 & \cellcolor{hi!24}0.1349 & \cellcolor{hi!19}0.0966 & \cellcolor{hi!15}0.0768 & -- & -- & \cellcolor{hi!21}0.638 & \cellcolor{hi!24}0.539 & \cellcolor{hi!24}0.990 \\
& \textbf{\method{} Distill} & \cellcolor{lo!21}164.9 & \cellcolor{lo!3}0.42 & \cellcolor{lo!6}27.46 & \cellcolor{hi!23}0.1329 & \cellcolor{hi!19}0.0977 & \cellcolor{hi!7}0.0722 & \cellcolor{hi!17}0.877 & \cellcolor{hi!17}0.777 & \cellcolor{hi!24}0.647 & \cellcolor{hi!6}0.534 & \cellcolor{hi!14}0.989 \\
& \textbf{\method{} E2E FT} & \cellcolor{lo!21}164.9 & \cellcolor{lo!3}0.42 & \cellcolor{lo!5}27.07 & \cellcolor{hi!21}0.1286 & \cellcolor{hi!16}0.0930 & \cellcolor{hi!3}0.0702 & \cellcolor{hi!17}0.881 & \cellcolor{hi!17}0.784 & \cellcolor{hi!23}0.645 & \cellcolor{hi!3}0.533 & \cellcolor{hi!14}0.989 \\
\cmidrule{2-13}
& CodeVideoModel & \cellcolor{lo!11}109.6 & \cellcolor{lo!24}17.95 & \cellcolor{lo!3}26.53 & \cellcolor{hi!16}0.1158 & \cellcolor{hi!17}0.0947 & \cellcolor{hi!10}0.0742 & \cellcolor{hi!24}0.918 & \cellcolor{hi!24}0.872 & \cellcolor{hi!21}0.638 & \cellcolor{hi!14}0.536 & \cellcolor{hi!24}0.990 \\
& \hspace{0.6em}\textbf{+ \method{}} & \cellcolor{lo!8}92.1 & \cellcolor{lo!3}0.42 & \cellcolor{lo!6}27.41 & \cellcolor{hi!21}0.1288 & \cellcolor{hi!19}0.0975 & \cellcolor{hi!8}0.0730 & \cellcolor{hi!16}0.874 & \cellcolor{hi!16}0.768 & \cellcolor{hi!23}0.645 & \cellcolor{hi!6}0.534 & \cellcolor{hi!14}0.989 \\
\midrule
\multirow{7}{*}{\makecell[l]{\textsc{LynnReal-}\\\textsc{Omni}}}
& Native & \cellcolor{lo!3}58.7 & -- & \cellcolor{lo!21}31.77 & \cellcolor{hi!7}0.0868 & \cellcolor{hi!9}0.0944 & \cellcolor{hi!3}0.0632 & \cellcolor{hi!6}0.820 & \cellcolor{hi!4}0.659 & \cellcolor{hi!3}0.708 & \cellcolor{hi!14}0.540 & \cellcolor{hi!14}0.979 \\
& PE + Code & \cellcolor{lo!3}59.8 & \cellcolor{lo!3}0.38 & \cellcolor{lo!24}32.32 & \cellcolor{hi!3}0.0740 & \cellcolor{hi!3}0.0740 & \cellcolor{hi!7}0.0660 & \cellcolor{hi!3}0.804 & \cellcolor{hi!3}0.649 & \cellcolor{hi!18}0.718 & \cellcolor{hi!3}0.533 & \cellcolor{hi!14}0.979 \\
& 3D Proxy & \cellcolor{lo!24}147.3 & \cellcolor{lo!24}17.95 & \cellcolor{lo!3}28.01 & \cellcolor{hi!24}0.1402 & \cellcolor{hi!16}0.1208 & \cellcolor{hi!24}0.0771 & -- & -- & \cellcolor{hi!22}0.721 & \cellcolor{hi!16}0.542 & \cellcolor{hi!24}0.980 \\
& \textbf{\method{} Distill} & \cellcolor{lo!20}129.8 & \cellcolor{lo!3}0.42 & \cellcolor{lo!5}28.38 & \cellcolor{hi!21}0.1311 & \cellcolor{hi!21}0.1402 & \cellcolor{hi!13}0.0698 & \cellcolor{hi!17}0.894 & \cellcolor{hi!16}0.800 & \cellcolor{hi!14}0.715 & \cellcolor{hi!21}0.545 & \cellcolor{hi!14}0.979 \\
& \textbf{\method{} E2E FT} & \cellcolor{lo!20}129.8 & \cellcolor{lo!3}0.42 & \cellcolor{lo!5}28.48 & \cellcolor{hi!20}0.1291 & \cellcolor{hi!17}0.1276 & \cellcolor{hi!21}0.0754 & \cellcolor{hi!17}0.893 & \cellcolor{hi!15}0.799 & \cellcolor{hi!14}0.715 & \cellcolor{hi!24}0.547 & \cellcolor{hi!24}0.980 \\
\cmidrule{2-13}
& CodeVideoModel & \cellcolor{lo!13}100.6 & \cellcolor{lo!24}17.95 & \cellcolor{lo!3}28.11 & \cellcolor{hi!22}0.1353 & \cellcolor{hi!19}0.1338 & \cellcolor{hi!24}0.0769 & \cellcolor{hi!24}0.936 & \cellcolor{hi!24}0.902 & \cellcolor{hi!24}0.722 & \cellcolor{hi!21}0.545 & \cellcolor{hi!14}0.979 \\
& \hspace{0.6em}\textbf{+ \method{}} & \cellcolor{lo!9}83.1 & \cellcolor{lo!3}0.42 & \cellcolor{lo!4}28.26 & \cellcolor{hi!17}0.1188 & \cellcolor{hi!24}0.1518 & \cellcolor{hi!12}0.0690 & \cellcolor{hi!17}0.891 & \cellcolor{hi!15}0.795 & \cellcolor{hi!16}0.717 & \cellcolor{hi!16}0.542 & \cellcolor{hi!3}0.978 \\
\bottomrule
\end{tabular}
\caption{Hard-Tier evaluation on the Blender/Three.js test suite (split details in Appendix~\ref{sec:appendix}). \textit{Time} reports mean end-to-end generation latency (\textit{E2E}) and 3D conditioning latency (\textit{Cond.}) on a single GPU. ``\textit{vs.\ 3D Proxy}'' measures CLIP-Sim and DINO-Sim against the 3D Proxy-conditioned video under identical prompt and seed. ``\textit{+ \method{}}'' replaces \textsc{CodeVideoModel}'s external rendering and reference VAE frontend with our proxy-free encoder.}
\label{tab:hard_biz64}
\ifarxiv\else\vspace{-4pt}\fi
\end{table*}

\begin{figure*}[t]
\centering
\includegraphics[width=0.88\textwidth]{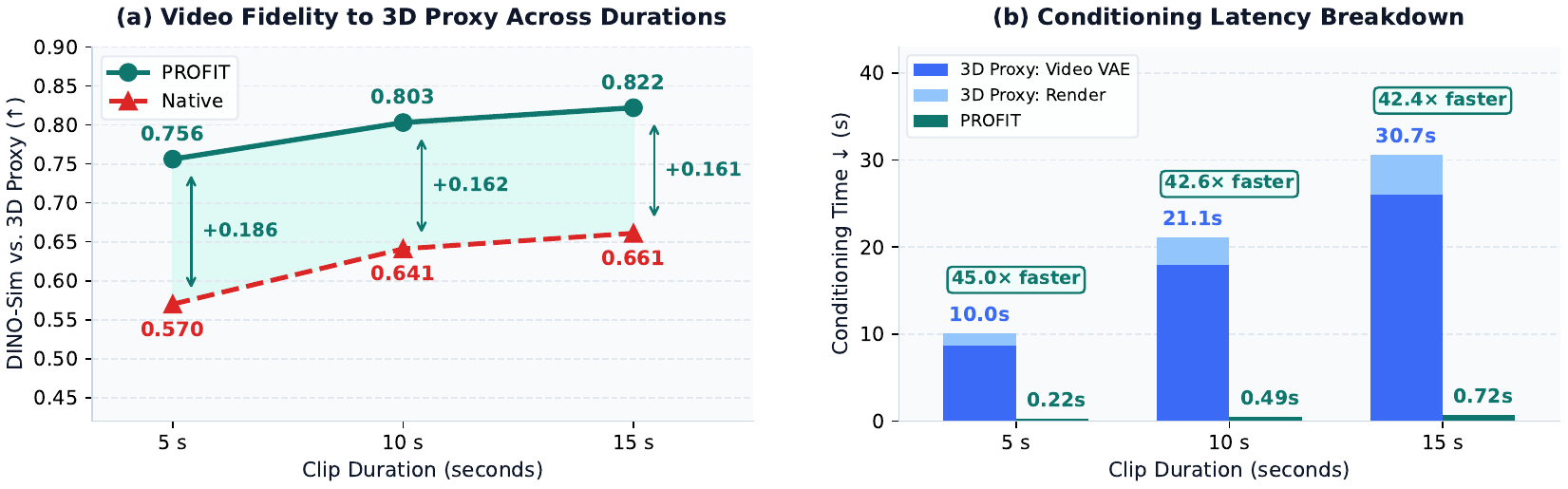}
\caption{\textbf{Scaling of proxy-free conditioning across 5\,s, 10\,s, and 15\,s multi-shot Hard-Tier scenes on \textsc{MiniMax-H3 Turbo}.} (a)~Across all three horizons, \method{} sustains high DINO similarity to rendered 3D proxies, maintaining a +0.161 to +0.186 gain over native generation. (b)~Conditioning latency for rendered proxies grows linearly with duration (with the frozen video VAE accounting for 85--87\% of the cost), while \method{} stays sub-second (42--45$\times$ faster).}
\label{fig:duration_scaling}
\end{figure*}

\paragraph{Results.}
Table~\ref{tab:hard_biz64} and Figure~\ref{fig:duration_scaling} summarize Hard-Tier performance across both backbones.
First, \method{} delivers strong real-video motion alignment, high proxy fidelity, and top visual quality while cutting conditioning latency by 43$\times$ and end-to-end latency by 1.11--1.13$\times$.
Because the frozen video VAE accounts for 85--87\% of proxy conditioning time, faster 3D rasterization alone cannot eliminate this bottleneck.
Over native generation, \method{} variants cut flow endpoint error by 3.4--6.3\,px (\textbf{Distill} on \textsc{LynnReal-Omni}; \textbf{E2E FT} on \textsc{MiniMax-H3 Turbo}), lift dense flow cosine by 1.51--1.57$\times$ (\textbf{Distill}) and camera alignment by 1.31$\times$ (\textbf{Distill}) to 1.61$\times$ (\textbf{+ \method{}}, exceeding 3D Proxy on both backbones), raise CLIP similarity by +0.074 (\textbf{Distill}) to +0.075 (\textbf{E2E FT}) and DINO similarity by +0.141 (\textbf{Distill}) to +0.174 (\textbf{E2E FT}), and achieve top image quality (\textbf{Distill}) and aesthetic quality (\textbf{E2E FT}).
Real-video end-to-end fine-tuning further lowers flow endpoint error to 27.07\,px and raises proxy DINO similarity to 0.784 on \textsc{MiniMax-H3 Turbo}, while lifting structural correlation (+0.0056) and achieving top aesthetic quality (0.547) and motion smoothness (0.980) on \textsc{LynnReal-Omni}.
Second, early-step injection (\textsc{CodeVideoModel}) and \method{} are directly complementary: replacing \textsc{CodeVideoModel}'s proxy frontend with \method{} (\textbf{+ \method{}}) cuts conditioning time by 43$\times$ and end-to-end latency by 1.19--1.21$\times$ (1.77--1.98$\times$ faster than 3D Proxy across backbones), while outperforming \textsc{CodeVideoModel} in dense flow cosine, camera alignment, and image quality on \textsc{MiniMax-H3 Turbo} and achieving top camera alignment on \textsc{LynnReal-Omni}.
Third, Figure~\ref{fig:duration_scaling} shows that \method{} sustains +0.161 to +0.186 higher DINO similarity than native generation across 5\,s, 10\,s, and 15\,s horizons while keeping conditioning sub-second as proxy conditioning grows linearly to 30.7\,s.
By contrast, appending compiled code as text tokens falls below native proxy similarity on both backbones.

\subsection{Ablation Studies}
\label{sec:ablations}

We run three controlled ablations on the 5\,s Hard-Tier \textsc{LynnReal-Omni} split to isolate our compiled input streams, latent regularization, and core pipeline design choices.

\paragraph{Compiled input representation.}
Holding the encoder architecture, training split, optimization schedule, and frozen backbone fixed, we train three distillation encoders from scratch by progressively enabling 3D geometry, scene attributes, and the 3D floor grid.
Table~\ref{tab:abl_streams} reports both latent reconstruction against rendered 3D proxy latents and generated-video motion alignment against real videos.
Every compiled stream yields monotonic gains across all five metrics: adding scene attributes improves latent fidelity, dense flow cosine, and camera alignment, while adding the 3D floor grid restores background parallax and drives the largest gain, cutting flow endpoint error by 1.31\,px and lifting camera-motion alignment by 25\% relative.

\begin{table}[t]
\centering
\small
\setlength{\tabcolsep}{\ifarxiv 8.0pt\else 2.0pt\fi}
\begin{tabular}{@{}lccccc@{}}
\toprule
\textbf{Input Streams} & \textbf{Cos\up} & \textbf{$\Delta_t$Cos\up} & \textbf{EPE\down} & \textbf{Flow\up} & \textbf{Cam\up} \\
\midrule
Geometry ($\vect{G}_{\text{geom}}$) & 0.9243 & 0.6348 & 20.57 & 0.0731 & 0.0937 \\
+ Attributes ($\vect{G}_{\text{attr}}$) & 0.9359 & 0.6563 & 20.39 & 0.0948 & 0.1094 \\
\textbf{+ Floor Grid (Full)} & \textbf{0.9531} & \textbf{0.6926} & \textbf{19.08} & \textbf{0.1048} & \textbf{0.1365} \\
\bottomrule
\end{tabular}
\caption{Ablation on compiled input streams (Hard Tier, \textsc{LynnReal-Omni}). Adding scene attributes and the 3D floor grid monotonically improves all five metrics and cuts flow endpoint error by 1.49\,px overall.}
\label{tab:abl_streams}
\end{table}

\paragraph{Latent regularization.}
Recall from Equation~\ref{eq:s2_loss} that real-video end-to-end fine-tuning includes an $L_2$ latent regularization term toward the distilled prediction to keep encoded latents close to the backbone's reference latent space.
Starting from the same distilled checkpoint under identical optimization settings, Table~\ref{tab:abl_reg} compares unregularized fine-tuning against latent-regularized fine-tuning.
Without regularization, gradients from the frozen backbone push predicted latents out of distribution, worsening flow endpoint error by 0.55\,px and camera alignment by 0.027 over distillation alone.
Enabling latent regularization recovers 0.38\,px in endpoint error and boosts camera-motion alignment to 0.1473.

\begin{table}[t]
\centering
\small
\setlength{\tabcolsep}{\ifarxiv 10.0pt\else 5.0pt\fi}
\begin{tabular}{@{}lccc@{}}
\toprule
\textbf{Fine-Tuning Setup} & \textbf{EPE\down} & \textbf{Flow\up} & \textbf{Cam\up} \\
\midrule
Distillation only & \textbf{19.08} & 0.1048 & 0.1365 \\
Without latent reg.\ ($\lambda_{\text{reg}}=0$) & 19.63 & \textbf{0.1131} & 0.1092 \\
\textbf{With latent reg.\ ($\lambda_{\text{reg}}=0.025$)} & 19.25 & 0.1064 & \textbf{0.1473} \\
\bottomrule
\end{tabular}
\caption{Ablation on latent regularization during end-to-end fine-tuning (Hard Tier, \textsc{LynnReal-Omni}). Latent regularization prevents latent drift, recovering 0.38\,px in flow endpoint error and improving camera alignment.}
\label{tab:abl_reg}
\end{table}

\paragraph{Core pipeline design choices.}
Table~\ref{tab:abl_core} isolates three core design choices on the same split: (a)
replacing our textureless neutral-gray proxy with the original shaded Blender and Three.js renders as \textit{Shaded 3D Proxy}; (b)
removing the 3D compiler and feeding tokenized raw code through a Transformer and cross-attention into the same 3D encoder as \textit{w/o Code Compiler}; 
and (c) training a randomly initialized 3D encoder solely with real-video fine-tuning as \textit{Stage 2 Only}.
Every component proves essential.
Conditioning on shaded renders causes the backbone to copy low-poly synthetic meshes and shading directly instead of generating realistic video.
Because the source assets match ground-truth motion, verbatim copying inflates raw optical-flow cosine, yet aesthetics drop by 0.062, DINO similarity plunges by 0.286 below \method{}, and flow endpoint error worsens by 0.71\,px.
Removing the code compiler degrades endpoint error by 2.24\,px and camera alignment by 0.055 because raw code lacks projected 3D layout.
Skipping Stage-1 distillation causes the steepest drop, increasing endpoint error by 3.37\,px, halving camera alignment, and cutting DINO similarity by 0.096, showing real-video fine-tuning alone cannot find the right reference latents from scratch.

\begin{table}[t]
\centering
\small
\setlength{\tabcolsep}{\ifarxiv 8.0pt\else 1.4pt\fi}
\begin{tabular}{@{}lccccc@{}}
\toprule
\textbf{Variant} & \textbf{EPE\down} & \textbf{Flow\up} & \textbf{Cam\up} & \textbf{AesQ\up} & \textbf{DINO\up} \\
\midrule
Shaded 3D Proxy & 19.96 & \textbf{0.1440} & \textbf{0.1740} & 0.492 & 0.515 \\
w/o Code Compiler & 21.49 & 0.0747 & 0.0920 & 0.543 & 0.754 \\
Stage 2 Only (w/o S1) & 22.62 & 0.0865 & 0.0653 & 0.553 & 0.705 \\
\textbf{\method{} (Full)} & \textbf{19.25} & 0.1064 & 0.1473 & \textbf{0.554} & \textbf{0.801} \\
\bottomrule
\end{tabular}
\caption{Ablation on core pipeline design choices (Hard Tier, \textsc{LynnReal-Omni}). Shaded renders leak synthetic CG appearance and collapse aesthetics and DINO similarity, while removing the code compiler or Stage-1 distillation sharply degrades motion alignment.}
\label{tab:abl_core}
\end{table}

\subsection{Qualitative Analysis}
\label{sec:qualitative}

\begin{figure*}[t]
\centering
\includegraphics[width=\ifarxiv 0.96\textwidth\else 0.88\textwidth\fi]{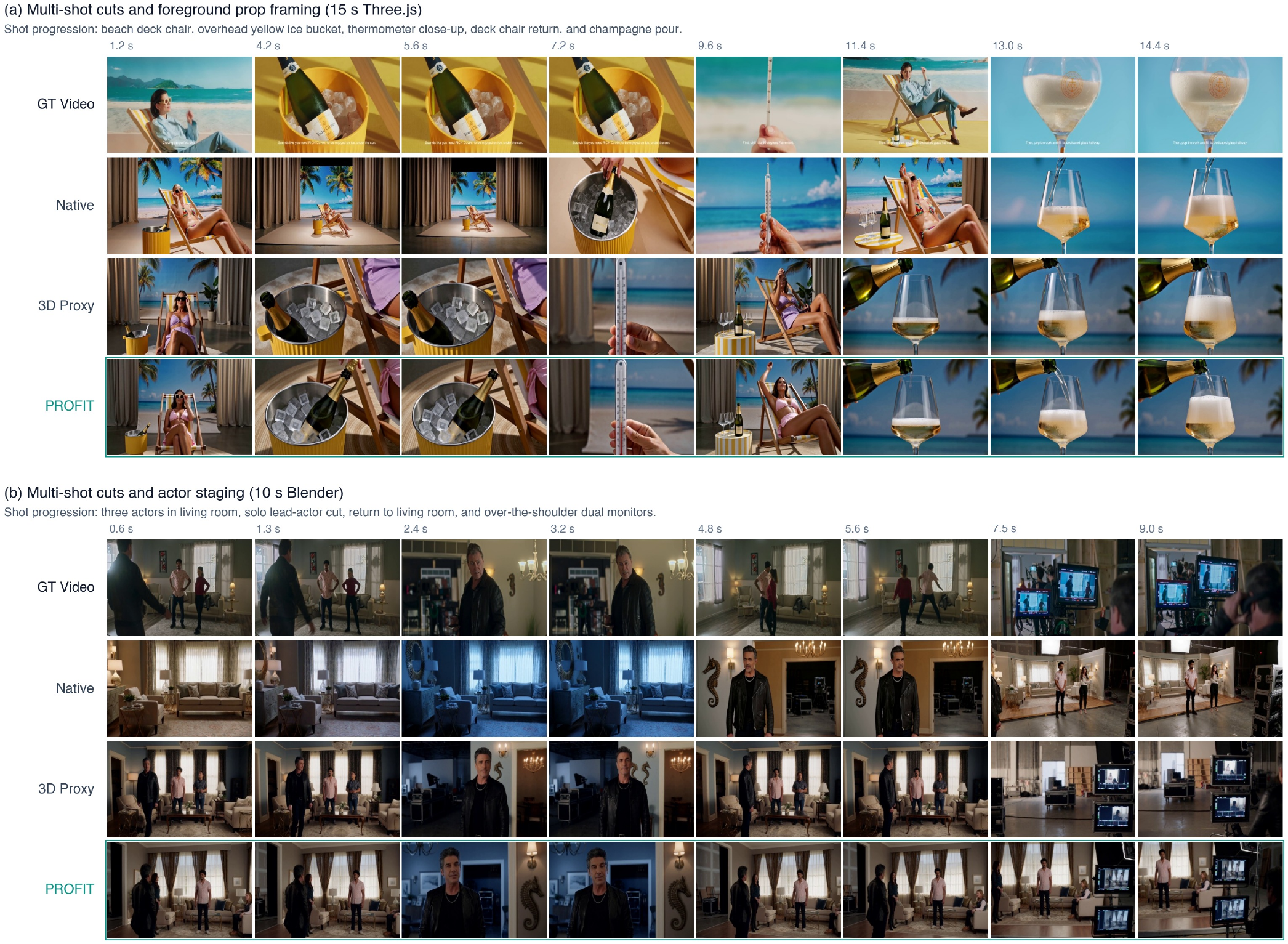}
\caption{Qualitative comparisons on multi-shot Hard-Tier scenes (\textsc{MiniMax-H3}). (a)~On a 15\,s Three.js beach studio sequence, native generation delays the yellow ice-bucket cut and omits the pouring bottle, whereas both 3D Proxy and proxy-free \method{} execute every coded shot transition and foreground prop in close synchrony at 42$\times$ lower conditioning latency. (b)~On a 10\,s Blender soundstage sequence, native generation leaves the opening set empty, misses the solo actor cut, and fails to cut to the dual monitors, while \method{} aligns with both ground-truth and 3D proxy staging across all four shots.}
\label{fig:qual_showcase}
\ifarxiv\else\vspace{-6pt}\fi
\end{figure*}

Figure~\ref{fig:qual_showcase} compares densely sampled frames on two multi-shot Hard-Tier scenes.

\paragraph{Multi-shot cuts and foreground prop framing.}
In Figure~\ref{fig:qual_showcase}a, a 15\,s Three.js scene progresses through five shots: a beach deck chair, an overhead close-up of a yellow ice bucket, a handheld thermometer, a return to the deck chair, and champagne pouring into a glass.
Native generation delays the yellow ice-bucket cut until 7.2\,s and omits the pouring bottle.
Although the Three.js script schedules the later cuts slightly earlier than the source video, 3D Proxy and \method{} execute every coded shot transition and foreground prop in close synchrony while \method{} cuts conditioning time from 30.7\,s to 0.72\,s.

\paragraph{Actor staging and soundstage camera cuts.}
Figure~\ref{fig:qual_showcase}b evaluates a 10\,s Blender soundstage sequence spanning four shots: three actors in a living-room set, a solo medium cut to the lead actor, a return to the living room, and an over-the-shoulder view behind stacked production monitors.
Native generation leaves the opening set empty, shifts the solo actor cut too late, and misses the dual-monitor cut at the end.
Without rendering any proxy video, \method{} matches both the ground-truth shot structure and rendered 3D proxy staging across all four shots while preserving natural lighting and character appearance.

\section{Conclusion}
\label{sec:conclusion}

We presented \method{}, a novel proxy-free code-to-video paradigm that removes external 3D proxy rendering and reference VAE encoding at inference.
It compiles 3D scene programs (Blender and Three.js) into per-frame geometry, scene attributes, and a 3D floor grid, which a 3D encoder maps directly into the frozen DiT's reference latent space.
This cuts conditioning latency by 42--240$\times$ over textureless 3D proxies and end-to-end latency by 1.11--1.57$\times$ (up to 1.96--2.12$\times$ with early-step injection).
Across both backbones, \method{} consistently outperforms native generation, matches or surpasses rendered 3D proxies. We envision this paradigm to inspire works that optimize code generators for DiT or enhance the code understanding capabilities of DiT.


\begingroup
\setlength{\bibsep}{3pt plus 1pt minus 1pt}
\bibliographystyle{plainnat}
\bibliography{custom}
\endgroup

\clearpage
\appendix
\section{Technical Details and Extended Results}
\label{sec:appendix}

\subsection{Compiled Input Representation and Latent Shape}
Both \textsc{MiniMax-H3 Turbo} and \textsc{LynnReal-Omni} encode reference videos into normalized latents $\vect{Z}_{\text{ref}} \in \R^{24 \times T \times 48 \times 72}$, with $T=32$ for 5\,s clips, $T=72$ for 10\,s clips, and $T=107$ for 15\,s clips.
For Hard-Tier Blender and Three.js programs, our compiler produces a 42-channel grid consisting of 24 channels for 3D geometry ($\vect{G}_{\text{geom}}$), 15 channels for scene attributes ($\vect{G}_{\text{attr}}$), and 3 channels for the 3D floor grid ($\vect{G}_{\text{grid}}$), paired with object category IDs and 6-DoF camera pose.
For Easy-Tier Blender scripts without scene-level lighting or prop attributes, the compiler uses the 27-channel subset combining 3D geometry and the 3D floor grid.

\subsection{3D Encoder Architecture and Distillation Weights}
Our 3D U-Net encoder contains 80.5M parameters.
Object category embeddings (dimension 64) are modulated by camera pose via FiLM and concatenated with the compiled input grid.
The encoder uses three resolution stages with channel widths 160, 320, and 480, two 8-head 3D attention blocks at the bottleneck without fixed temporal positional tables so the model generalizes across clip durations, and a trilinear upsampling decoder with skip connections projecting to 24 latent channels.

In Stage-1 proxy distillation (Equation~\ref{eq:s1_loss}), we use the following loss weights: 0.55 for foreground-weighted $\ell_1$, 0.45 for foreground-weighted $\ell_2$, $\lambda_{\text{fg}}=0.25$ for foreground cosine alignment, 0.40 for temporal-difference $\ell_1$, 0.30 for temporal-direction cosine, 0.08 for temporal log-amplitude matching, and $\lambda_{\text{sp}}=0.30$ for spatial gradient $\ell_1$.

\subsection{Training and Inference Hyperparameters}
\begin{itemize}
    \item \textbf{Stage-1 proxy distillation:} Trained from scratch with AdamW, learning rate $3\times 10^{-4}$, cosine learning-rate decay, and BF16 precision across 8 GPUs (2,500 steps on Easy Tier; 5,742 5\,s clips plus 612 multi-duration 10\,s and 15\,s windows on Hard Tier).
    \item \textbf{Stage-2 real-video fine-tuning:} Optimized end-to-end through the frozen Ref2V DiT for 60 steps at batch size 8 (480 paired real videos), using learning rate $1.5\times 10^{-5}$ ($2\times 10^{-5}$ on Hard-Tier \textsc{MiniMax-H3 Turbo}) and latent regularization weight $\lambda_{\text{reg}}=0.025$.
    \item \textbf{Noise schedules:} Flow-matching shift $\sigma_{\text{shift}}=12.0$ on \textsc{MiniMax-H3 Turbo} (with high-noise structural timestep sampling $\sigma \in [0.75, 0.99]$ for multi-duration Hard-Tier fine-tuning), and discrete 4-step noise alignment $\sigma \in \{1.0, 0.973, 0.9231, 0.8\}$ on \textsc{LynnReal-Omni}.
    \item \textbf{Inference:} 8-step BF16 sampling at 768p for \textsc{MiniMax-H3 Turbo} (merging the official 8-step Turbo LoRA adapter at scale $\alpha/r = 8/128$) and 4-step BF16 sampling for \textsc{LynnReal-Omni}, with prompt enhancement enabled for all methods.
\end{itemize}

\subsection{Benchmark and Dataset Splits}
\begin{itemize}
    \item \textbf{Easy-Tier Evaluation (438 public cases):} \textsc{T2V-CompBench} (150 prompts across Spatial, Action, and Motion Binding), \textsc{Physion} (160 trials across all eight 3D rigid-body physics scenarios: Collide, Contain, Dominoes, Drape, Drop, Link, Roll, and Support), \textsc{MoveBench} (64 trajectory-following cases with a shared first frame), and \textsc{VBench} (64 visual quality cases). On \textsc{T2V-CompBench} and \textsc{VBench}, \textsc{Gemma-4-12B} authors each Blender primitive script from text alone. On \textsc{Physion} and \textsc{MoveBench} (which evaluate script-conditioned trajectory and contact controllability), scripts are constructed from benchmark physics-simulation trajectories (\textsc{Physion}) and benchmark 2D point tracks plus first-frame masks converted to bounding-box trajectories and unprojected onto a fixed depth plane under standard pinhole intrinsics (\textsc{MoveBench}, without 3D reconstruction from future test frames). On \textsc{Physion}, generated RGB videos are evaluated over 11 uniformly sampled frames by segmenting the bright red agent and yellow target via HSV color thresholding (largest connected component), computing projected 2D bounding-box IoU against ground-truth boxes and physical contact accuracy via dilated mask overlap.
    \item \textbf{Easy-Tier Training:} 1,997 disjoint open-source 3D proxy clips curated from \textsc{PE-Video}~\citep{bolya2025perception} (reconstructed via object tracking, monocular depth, and camera-motion estimation) and \textsc{HOT3D}~\citep{banerjee2025hot3d} (converted from ground-truth 3D poses and trajectories), represented as Blender primitive scripts, rendered into textureless 3D proxy videos, and encoded by each backbone's frozen video VAE; for Stage-2 end-to-end fine-tuning, we use only the exact 480 paired real videos consumed during the unified 60-step optimization (batch size 8 on both backbones) and 24 held-out clips for validation.
    \item \textbf{Hard-Tier Data Curation and Splits:} Source real videos are movie, ads, and game video clips from our organization (we have acquired approval for the usage). We first discard unreadable or corrupted clips as well as clips shorter than 5\,s or longer than 30\,s. For each retained clip, \textsc{GPT-6 Astra} authors a Blender or Three.js scene program and constructs the corresponding asset-based 3D proxy. Human annotators then compare each constructed 3D proxy against the ground-truth real video clip and filter out samples exhibiting clear layout, trajectory, or camera-motion discrepancies. From the verified pool, we use 5,742 paired production videos and Blender / Three.js scripts plus 612 multi-duration 10\,s/15\,s windows for Stage-1 distillation, and 480 paired real videos for Stage-2 end-to-end fine-tuning. The disjoint 5\,s held-out test set contains 54 verified real videos (29 Blender + 25 Three.js), which is used for the controlled ablations in Tables~\ref{tab:abl_streams}--\ref{tab:abl_core}. For the main Hard-Tier evaluation (Table~\ref{tab:hard_biz64}) on both \textsc{MiniMax-H3 Turbo} and \textsc{LynnReal-Omni}, we evaluate the same balanced 2:1:1 test suite of 108 clips consisting of all 54 verified 5\,s clips plus 27 matched multi-shot scenes evaluated at both 10\,s and 15\,s (54$\times$5\,s + 27$\times$10\,s + 27$\times$15\,s).
    \item \textbf{Latency Measurement Protocol:} All timings in Tables~\ref{tab:easy_278} and~\ref{tab:hard_biz64} and Figure~\ref{fig:duration_scaling}b are measured on the same single GPU in BF16. Because \textsc{MiniMax-H3 Turbo} and \textsc{LynnReal-Omni} share the same reference video VAE and 3D encoder architecture, conditioning latency is identical across backbones and is timed per clip over the full test sets (all 214 \textsc{Gemma-4} Blender scripts for Easy Tier: 3D Proxy $12.43 \pm 2.76$\,s vs.\ \method{} $0.05 \pm 0.01$\,s; all 108 2:1:1 clips for Hard Tier: 3D Proxy $17.95 \pm 8.61$\,s vs.\ \method{} $0.42 \pm 0.26$\,s). End-to-end generation latency sums the full-set mean conditioning latency with single-GPU DiT denoising and video VAE decoding latency measured per duration (5\,s, 10\,s, 15\,s) and injection mode (warmup followed by repeated runs, aggregated using the 2:1:1 weights for Hard Tier).
\end{itemize}

\subsection{Prompt Templates}
\label{sec:prompt_templates}

All methods share identical enhanced prompts for each test case.
For reference-conditioned arms (\textbf{3D Proxy}, \textbf{CodeVideoModel}, and \method{}), we prepend the standard backbone instruction ``\texttt{Use <Video 1> for motion and spatial layout.}'' to the enhanced prompt.
For the text-only \textbf{PE + Code} baseline, we append the compiled 3D scene summary directly to the enhanced prompt without a reference video latent.

\paragraph{Prompt Enhancement (PE) System Prompt.}
\begin{quote}\small\ttfamily\raggedright
You are a concise cinematic prompt enhancer for a video generation model. Rewrite the user's short video description into one rich, concrete, photorealistic English paragraph (45--70 words) adding natural lighting, textures, environment, and atmosphere while strictly preserving every original subject, color, spatial relationship, occlusion order, and camera movement without changing any facts. Output ONLY the rewritten paragraph, with no preamble or quotes.
\end{quote}

\paragraph{Easy-Tier 3D Scene Program Generation (\textsc{Gemma-4-12B}).}
\begin{quote}\small\ttfamily\raggedright
You are a 3D video scene programmer. Given a text video prompt, output ONLY a clean, standalone executable Blender Python (import bpy) 3D scene script (no markdown explanation outside code) describing a 5-second (frames 1 to 120 at 24 fps) primitive-based 3D scene. Coordinate system (standard Blender Z-up meters): +X is camera right, +Y is forward depth away from camera (place visible subjects at Y in [2.2, 7.5], X in [-2.8, 2.8], Z in [0.4, 2.8]). Camera starts at location=(0.0, 0.0, 1.6), rotation\_euler=(math.radians(90.0), 0.0, 0.0) looking along +Y, lens=35.0 (36mm sensor). Animate camera motion when requested (pan, tilt, dolly, truck) using cam.keyframe\_insert. Create 1 to 4 foreground 3D objects using bpy.ops.mesh.primitive\_cube\_add, primitive\_uv\_sphere\_add, primitive\_cylinder\_add, or primitive\_cone\_add, set obj.name, and animate each object with 3 keyframes at frames 1, 60, and 120 via obj.location, obj.scale, and obj.keyframe\_insert. Faithfully encode left/right (X), above/below (Z), front/back occlusion (smaller Y is closer), and motion trajectories across frames 1 -> 60 -> 120. Output ONLY valid Python code starting with import bpy.
\end{quote}

\end{document}